\documentclass[journal]{IEEEtran}

\usepackage{amsmath,amssymb,amsfonts,soul,xcolor}
\usepackage{amsthm}
\usepackage{algorithm}
\usepackage{algpseudocode}
\usepackage{array}
\usepackage{graphicx}
\usepackage{booktabs}
\usepackage{multirow}
\usepackage{siunitx}
\usepackage{subcaption}
\usepackage{xcolor}
\usepackage{tikz}
\usetikzlibrary{arrows.meta,positioning,calc,fit,backgrounds}
\usepackage{textcomp}
\usepackage{url}
\usepackage{cite}
\usepackage[hidelinks]{hyperref}
\usepackage[capitalize,noabbrev]{cleveref}
\usepackage{stfloats}
\usepackage{placeins}

\newcommand{\cmdvx}{v_x}                    
\newcommand{\cmdwz}{\omega_z}               
\newcommand{\cmd}{\mathbf{u}}               
\newcommand{\residual}{\mathbf{a}}          
\newcommand{\policy}{\pi_{\theta}}          
\newcommand{\methodname}{\mbox{L2M-RC}}      

\theoremstyle{plain}

\begin{document}

\title{
L2M-RC: Calibration-Free Language-to-Motion Control under Hardware Variation via Residual Reinforcement Learning
}

\author{Musabbir~Al~Momit$^{1}$, Sajan~Bhujel$^{1}$, Alex~Lowenstein$^{2}$, Jielun~Zhang$^{3}$,
Yutian~Pang$^{4}$, and Jueming~Hu$^{1}$%
\thanks{$^{1}$Department of Mechanical Engineering, University of Oklahoma, Norman, OK 73019,
USA (e-mail: \mbox{\{musabbir.momit, sajan.bhujel, jueming\}@ou.edu}).
$^{2}$Department of Mechanical Engineering and $^{3}$School of Electrical Engineering and
Computer Science, University of North Dakota, Grand Forks, ND 58202, USA (e-mail:
\mbox{alexander.lowenstein@und.edu}; \mbox{jielun.zhang@und.edu}).
$^{4}$Department of Aerospace Engineering and Engineering Mechanics, University of Texas at
Austin, Austin, TX 78712, USA (e-mail: \mbox{yutian.pang@austin.utexas.edu}).
\emph{(Corresponding author: Jueming Hu.)}}}

\markboth{Preprint, October~2026}%
{Momit \MakeLowercase{\textit{et al.}}: L2M-RC: Calibration-Free Language-to-Motion Control}

\maketitle

\begin{abstract}
Natural language provides an intuitive robot-command interface, but a language-derived
command is useful only if a low-level controller realizes it consistently across nominally
identical differential-drive robots. Manufacturing, assembly, wear, and wheel flex introduce
per-robot variation in effective wheel geometry and wheel--ground contact, changing the
wheel-speed demand required for the same commanded motion. Consequently, a nominal
differential-drive controller can produce different trajectories across robots under the same
velocity command. Global-pose feedback can reduce this discrepancy but requires localization,
while parameter identification requires a dedicated calibration procedure for each
robot. This paper presents \emph{Language-to-Motion Residual Control} (\methodname{}), a
language-to-motion pipeline that connects free-form instruction understanding to
calibration-free low-level control. A language model fine-tuned with low-rank adaptation maps instructions to
structured actions, a deterministic decoder converts them into velocity commands, and residual
reinforcement learning corrects nominal wheel-speed commands using onboard motion signals
only. Training uses domain randomization across wheel-geometry variants and requires neither global-position feedback nor robot-specific parameter measurements. The fine-tuned parser produces correct executable velocity-command sequences on the held-out
executable instruction set. Across studies requiring the robot to execute straight-line, constant-curvature,
and sequential motion instructions on unseen wheel-geometry variants, \methodname{} achieves
lower position root-mean-square error than the nominal, PID, and pure reinforcement learning
controllers in every case. These results
demonstrate a unified language-to-motion pipeline that translates natural-language instructions
into executable commands and consistently realizes the intended motion across hardware
variation without per-robot calibration.
\end{abstract}


\section{Introduction}
\label{sec:introduction}

\IEEEPARstart{R}{ecent} advances in large language models (LLMs) have increased interest in
embodied agents that extend foundation-model capabilities to physical robots
\cite{ahn2022saycan,liang2023codeaspolicies,wang2024prompt}. At the same time, collaborative teams of nominally identical mobile robots are increasingly
deployed for warehouse transport, last-mile delivery, agricultural monitoring, and research
swarms~\cite{wurman2008warehouse,gonzalezdesantos2017fleets,morais2025fleet}. Extending foundation-model capabilities to such multi-robot
deployments, however, is challenging because each robot can realize the same
requested motion differently under a common controller. Manufacturing tolerances, assembly variation, gearbox backlash, wheel wear, wheel flex,
and battery-dependent motor characteristics create this discrepancy. In this study, per-robot
wheel geometry changes the effective rolling radius, contact geometry, and wheel-speed demand
required for a commanded motion. Motor asymmetry, deadband, traction imbalance, and
flex-induced wheel wobble further alter how that demand is realized.

\begin{figure}[!t]
\centering
\includegraphics[width=\columnwidth]{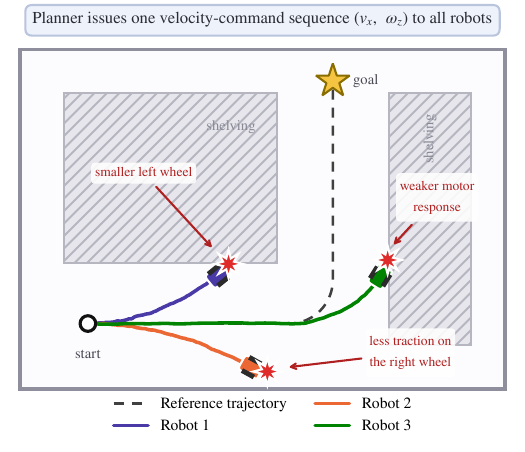}
\caption{Effect of hardware variation on motion generated by the same velocity-command sequence. The dashed curve denotes the reference trajectory. Differences in wheel geometry, motor response, and wheel--ground contact cause nominally identical robots to follow different trajectories. The schematic illustrates possible failure modes rather than measurements.}
\label{fig:motivation}
\end{figure}

The velocity-command interface connects instruction interpretation to physical control. A
language parser maps a human instruction to structured actions, and a deterministic decoder
converts those actions to a sequence of forward-speed and yaw-rate commands. An upstream
planner can provide commands through the same interface: a global planner produces a path,
and a local planner or pursuit law such as pure pursuit~\cite{coulter1992pure} converts that
path to velocity commands. The low-level controller maps each command to wheel targets. Motor
asymmetry or unequal wheel--ground contact can then cause a nominal controller to veer
persistently to one side or to turn more or less than commanded. \Cref{fig:motivation}
illustrates the different motions that the same nominal controller can produce on physically
distinct robots.

The classical approach to correcting the mismatch between a velocity command and achieved
motion is \emph{per-robot
calibration}~\cite{borenstein1996measurement,degiorgi2023calibration}. Kinematic
re-parameterization measures the physical
parameters of an individual robot, such as its effective wheel geometry, and applies one
correction to every command; the measured parameters nevertheless describe only that robot.
A feedback controller, typically PID~\cite{stefek2020energy}, rejects part of the variation
that was not present during
tuning and can therefore transfer across robots. Its gains, however, are selected at one
operating point. Deadband, saturation, and other actuation nonlinearities make its behavior at
a different command condition difficult to infer from that point. Re-parameterization requires
a measurement for every robot, whereas PID requires a choice of tuning point. Neither approach
provides a shared controller without per-robot measurement or tuning.

Reinforcement learning (RL) learns control policies from interaction rather than from a measurement of each robot. Learned low-level
controllers have produced policies robust to model error and to distributions of
dynamics in legged locomotion and manipulation
\cite{hwangbo2019legged,lee2020rough,rudin2022minutes,peng2018dynamics}. Applied directly
from observations to wheel commands, however, RL discards kinematic structure that is already
known. A policy that relearns the nominal differential-drive mapping while also compensating
for hardware discrepancy solves a harder problem than necessary. This redundant relearning
reduces sample efficiency~\cite{silver2018residual,johannink2019residual} and can reduce
steady-state tracking accuracy relative to a controller that retains the known mapping.

\emph{Residual reinforcement learning} combines a conventional controller with a learned
additive correction \cite{silver2018residual,johannink2019residual}. The conventional
controller provides the known component of the action, while the policy learns the discrepancy
that the conventional model does not capture. The decomposition preserves known structure and directs
learning to the remaining control error.

Building on residual RL and language-model interpretation of free-form instructions, this
paper develops \emph{Language-to-Motion Residual Control} (\methodname{}) for calibration-free
motion control across physically distinct differential-drive robots. Its language interface
converts free-form instructions to velocity commands, and its residual control stage tracks
those commands by combining nominal differential-drive kinematics with learned corrections.
Training across hardware configurations produces a controller that operates from onboard motion
signals without global-position feedback or per-robot parameter measurement. The specific contributions are as follows:

\begin{itemize}
  \item \methodname{} fine-tunes a pretrained instruction-tuned language model with LoRA for the specific action vocabulary of its decoder and the motion
  capabilities of the differential-drive robot platform. The parser preserves stated magnitudes
  and units and refuses instructions that omit a required magnitude or request an unsupported
  capability.

  \item \methodname{} formulates cross-robot velocity-command tracking as a residual RL
  problem using onboard motion signals without a global position estimate and an explicit
  wheel-geometry, actuation, and wheel--ground model. One policy per command family is trained
  under domain randomization and evaluated against nominal, PID, and pure RL controllers
  with the same reward and training budget.

  \item The fine-tuned parser produces correct executable command sequences for all $22$ unseen
  instructions. Across straight-line, constant-curvature, and sequential-command studies on
  unseen wheel-geometry variants, the residual policies hold position RMSE to
  \SIrange{0.05}{0.21}{\meter}. PID performance depends on its selected tuning point, and the
  pure RL controller is less accurate than the residual formulation under the same
  training budget.
\end{itemize}

The remainder of the paper is organized as follows. \Cref{sec:related} reviews language
interfaces, classical differential-drive control, and learned low-level control. \Cref{sec:prelim}
introduces the language model, low-rank adaptation, and the learning formulation.
\Cref{sec:problem} formalizes the cross-robot motion-control objective and the hardware plant. \Cref{sec:method}
presents the parser and decoder, residual controller, and domain-randomized training.
\Cref{sec:setup} describes the experimental variants, baseline controllers, metrics, and case
studies. \Cref{sec:results} reports language-interface and motion-control results, and
\cref{sec:conclusion} concludes the paper.

\section{Related Work}
\label{sec:related}

The literature relevant to this work can be organized into four main areas: language interfaces
to robot motion, control under hardware variation, residual and pure reinforcement learning, and
cross-robot generalization. The following subsections review representative work in each area
and highlight the limitations that motivate \methodname{}.

\subsection{Language Interfaces to Robot Motion}
\label{subsec:rel-language}

Large language models translate free-form human instructions into robot actions by selecting
from a library of low-level skills~\cite{ahn2022saycan} or by generating executable programs
that invoke control primitives~\cite{liang2023codeaspolicies}. Other systems map language to
a continuous representation that a lower-level method realizes: foot-contact patterns for a
locomotion controller~\cite{tang2023saytap}, reward parameters for a trajectory
optimizer~\cite{yu2023language}, and landmarks grounded in a topological map for a navigation
policy~\cite{shah2023lmnav}. Parameter-efficient fine-tuning, including low-rank adaptation
(LoRA)~\cite{hu2021lora}, supports specialization to the specific command grammar accepted by a
command decoder.

Although the representations differ, each system relies on a lower-level controller to realize
the command it provides. Existing evaluations commonly assess interpretation or execution on one
robot and do not examine physical variation across nominally identical robots. For wheeled
robots, a velocity-command sequence links interpretation to physical control. Consequently,
these evaluations do not establish whether a shared low-level controller realizes the same
sequence consistently across physically distinct robots.

\subsection{Control under Hardware Variation}
\label{subsec:rel-classical}

Differential-drive kinematics and wheel-level feedback control are well
established~\cite{siegwart2011introduction,tzafestas2018mobile}. PID and model-based feedback
are commonly used for wheel-speed and velocity tracking~\cite{stefek2020energy}.
Pose-level trajectory tracking uses a measured pose and a reference pose in a tracking law,
backstepping design, or predictive controller~\cite{kanayama1990stable,fierro1997control,jiang1997tracking,klancar2007tracking}.
Systematic-error calibration identifies physical parameters of an individual robot, including
unequal wheel diameters and wheelbase uncertainty~\cite{borenstein1996measurement,martinelli2007simultaneous,degiorgi2023calibration}.
Actuator-compensation methods address nonlinearities such as deadzone and
saturation~\cite{tao1994adaptive,wang2004robust}. Together, these methods provide low-level
control but not a shared controller that accommodates unmeasured variation across robots.

These methods correct different parts of the control path. Kinematic calibration changes the
parameters of the nominal mapping, and actuator compensation modifies the mapping after a
nonlinearity has been identified. Feedback corrects observed tracking error, whereas
pose-level tracking also requires localization feedback. The first two approaches depend on
a model or measurement of the individual robot, and feedback gains are selected for an
operating condition. Achieving control without localization feedback or per-robot calibration requires a wheel-target
correction learned from onboard motion while retaining known differential-drive structure.
Residual RL provides this combination.

\subsection{Residual and Pure Reinforcement Learning}
\label{subsec:rel-residual}

Residual reinforcement learning combines a nominal controller with a learned additive
correction~\cite{silver2018residual,johannink2019residual}. The nominal controller retains
the known model, and the learned term compensates for plant behavior that the model does not
represent. Residual methods have been applied to contact-rich
manipulation~\cite{johannink2019residual,schoettler2020deep,davchev2022residual}, and related
hybrid methods combine known models with learned components across control
domains~\cite{hewing2020learning}. Residual formulations have also been applied to
mobile-robot navigation and aerial trajectory tracking~\cite{rana2020residual,zhang2025proxfly}.
These studies demonstrate the value of retaining a model while learning a correction, but they
do not evaluate a shared differential-drive policy across robots with wheel-geometry variation.

The corresponding comparison is \emph{pure reinforcement learning}, in which a policy maps
observations directly to control commands without a nominal kinematic mapping
~\cite{tai2017virtual,hwangbo2017control,ferede2024endtoend,momit2026deep}. Learned
motor-level controllers use this direct mapping from observations to
actuation~\cite{hwangbo2017control,momit2026deep}. The two formulations therefore differ in
whether the known velocity-to-wheel mapping is retained: residual RL corrects its wheel
targets, whereas pure RL produces those targets directly. A matched comparison of residual and pure RL can isolate whether retaining the nominal
velocity-to-wheel mapping improves cross-robot tracking at a fixed training budget.

\subsection{Cross-Robot Generalization}
\label{subsec:rel-dr}

A shared policy can serve several robots only if it performs consistently across their physical
variation. Domain randomization addresses this requirement by training the policy on simulated
conditions sampled from a distribution. The trained policy is then deployed without adaptation
or a per-robot description~\cite{tobin2017domain,peng2018dynamics,andrychowicz2020learning}.
Randomized training has supported sim-to-real transfer in perception and control, including
policies transferred to physical legged systems~\cite{hwangbo2019legged,lee2020rough,rudin2022minutes}.
GPU-accelerated simulators make training over such distributions practical
~\cite{makoviychuk2021isaac,mittal2023orbit}. Other approaches estimate the deployment
condition and condition the policy on the estimate through explicit or implicit system
identification~\cite{yu2017preparing,kumar2021rma}, or provide a hardware description as a
policy input~\cite{chen2018hardware} or through an architecture that reflects the morphology
~\cite{huang2020onepolicy}. Such approaches require a per-robot description or identification
signal, neither of which is available in a calibration-free deployment.

The reviewed studies address language interfaces to robot motion, control under hardware
variation, residual and pure reinforcement learning, and cross-robot generalization separately. To the best of our knowledge,
integrating language interpretation with low-level control across physically distinct robots
without a per-robot description or identification signal remains unexplored, despite its
potential to support intuitive command of collaborative robot teams. \methodname{} addresses
this gap by integrating a language interface with residual control.

\section{Preliminaries}
\label{sec:prelim}

This section introduces the learning components used by the language and control stages. The
language parser is fine-tuned through low-rank adaptation (LoRA). The control stage is posed as a partially
observable Markov decision process and optimized with proximal policy optimization.

\subsection{Instruction Parsing and Low-Rank Adaptation}
\label{subsec:lora}

The language parser maps a tokenized instruction $w$ to a structured action sequence
$y=(y_1,\dots,y_n)$. A model with parameters $\psi$ defines the conditional distribution
\begin{equation}
\label{eq:lm}
p_{\psi}(y \mid w) = \prod_{i=1}^{n} p_{\psi}\big(y_i \mid y_{<i},\, w\big).
\end{equation}
Supervised fine-tuning on reference pairs $(w,y)$ minimizes the negative log-likelihood of the
reference sequence,
\begin{equation}
\label{eq:sft}
\mathcal{L}(\psi) = -\sum_{i=1}^{n} \log p_{\psi}\big(y_i \mid y_{<i},\, w\big).
\end{equation}

Low-rank adaptation (LoRA) fine-tunes a pretrained model without updating every weight
matrix~\cite{hu2021lora}. For a frozen projection $W\in\mathbb{R}^{d\times k}$, LoRA uses
\begin{equation}
\label{eq:lora}
W' = W + \frac{\alpha_r}{r}\,BA, \qquad
B\in\mathbb{R}^{d\times r}, \quad A\in\mathbb{R}^{r\times k},
\end{equation}
where $r\ll\min(d,k)$ is the update rank and $\alpha_r$ scales its magnitude. The pretrained
matrix $W$ remains fixed, and only $A$ and $B$ are trained.

\subsection{Markov Decision Process and Partial Observability}
\label{subsec:pomdp}

A Markov decision process (MDP) represents sequential interaction by the tuple
$(\mathcal{S},\mathcal{A},P,R,\gamma)$, in which the state needed for decision making is fully
observed. At time $t$, the agent observes $s_t\in\mathcal{S}$, selects $a_t\in\mathcal{A}$,
receives the scalar reward $R(s_t,a_t,s_{t+1})$, and transitions according to
$P(s_{t+1}\mid s_t,a_t)$. The discount factor $\gamma\in[0,1)$ weights future rewards in the
return.

A partially observable MDP (POMDP) describes the same sequential decision process when the
state is not fully available to the agent. It extends the MDP tuple to
$(\mathcal{S},\mathcal{A},P,R,\Omega,O,\gamma)$ with an observation space $\Omega$ and an
observation model $O(o_t\mid s_t)$~\cite{kaelbling1998planning}. The state continues to evolve
under $P$, but the agent receives an observation $o_t\sim O(\cdot\mid s_t)$ rather than the
state itself. Distinct states can therefore produce the same current observation. The policy can
use the observation--action history $h_t=(o_1,a_1,\ldots,o_t)$ to incorporate information from
past measurements~\cite{subramanian2022approximate}.

\subsection{Proximal Policy Optimization}
\label{subsec:ppo}

Proximal policy optimization (PPO) is an on-policy actor--critic method for optimizing a
stochastic policy in an MDP~\cite{schulman2017ppo}. The residual action is continuous, so the
policy directly parameterizes a distribution over wheel-target corrections. PPO maximizes the
expected discounted return
\begin{equation}
\label{eq:rl-objective}
J(\pi)=\mathbb{E}_{\pi}\!\left[\sum_{t=0}^{\infty}\gamma^{t}R(s_t,a_t,s_{t+1})\right].
\end{equation}

Given transitions collected by a sampling policy $\pi_{\theta_{\mathrm{old}}}$, PPO limits the
change to the updated policy $\policy$ through the clipped objective
\begin{equation}
\label{eq:ppo-clip}
L(\theta)=\mathbb{E}_t\!\left[\min\!\big(\varrho_t(\theta)\hat{A}_t,\;
\operatorname{clip}\!\big(\varrho_t(\theta),\,1-\epsilon,\,1+\epsilon\big)\hat{A}_t\big)\right],
\end{equation}
where $\varrho_t(\theta)=\policy(a_t\mid o_t)/\pi_{\theta_{\mathrm{old}}}(a_t\mid o_t)$ is
the likelihood ratio and $\hat{A}_t$ is an advantage estimate. Generalized advantage
estimation~\cite{schulman2016gae} computes $\hat{A}_t$ from multi-step temporal-difference
residuals.

\section{Problem Formulation}
\label{sec:problem}

A natural-language instruction is converted to a velocity-command sequence by the parser
and deterministic decoder. This section formulates the cross-robot control problem for
tracking each command. It defines the tracking objective, models the actuation and
wheel--ground effects that alter the achieved wheel response, and analyzes their effect on
nominal control.

\subsection{Cross-Robot Trajectory Tracking}
\label{subsec:task}

At control step $t$, the velocity command $\cmd_t=(v_{x,t},\omega_{z,t})^{\top}$
specifies the forward speed and yaw rate of a differential-drive robot. The low-level
controller maps $\cmd_t$ to the achieved velocity $\hat{\cmd}_t$. Each robot is indexed by hidden parameters $\xi$, and $p(\xi)$ denotes their
distribution across robots of the same design. The quantity that varies across robots in this study is the
effective wheel-geometry scale $\rho(\xi)$ defined in \cref{subsec:plant}. It scales the
geometry of the right wheel alone, so the two wheels of one robot differ in effective rolling
radius, in contact geometry, and in the wheel-speed demand for a given body velocity. The controller receives only onboard
measurements and the current velocity command; it receives no per-robot measurement of $\xi$.
This absence of a per-robot measurement defines the calibration-free setting.

The observation contains no global-position estimate. Global-position feedback can reduce
accumulated path error, but obtaining it introduces a separate localization problem with its
own sensing and state-estimation assumptions, often involving a map or another external
reference~\cite{fox1999markov,cadena2016slam}. The controller in this study instead uses
onboard motion signals to track the velocity command. Restricting the controller to those
signals evaluates whether the low-level controller realizes the requested velocity on each
robot, rather than whether a localization loop corrects position error after it has accumulated.
The reference trajectory obtained by integrating the velocity command is used only to compute
position error after the trial; it is not available to the controller.

Let the tracking error be
\begin{equation}
\label{eq:tracking-error}
\eta_t = \big\lVert \cmd_t - \hat{\cmd}_t \big\rVert.
\end{equation}
For each command family, the control objective is a single controller $\policy$, deployed
across the robot distribution without per-robot parameters, that minimizes expected accumulated
tracking error,
\begin{equation}
\label{eq:objective}
\min_{\theta}\;
\mathbb{E}_{\xi \sim p(\xi)}\,
\mathbb{E}_{\tau \sim \policy,\,\xi}
\!\left[\, \sum_{t} \eta_t \,\right],
\end{equation}
where $\tau$ is the trajectory induced by $\policy$ on the robot with parameters $\xi$. The expectation over
$p(\xi)$ distinguishes this objective from fitting a controller to one robot: a controller
tuned for a particular $\xi$ does not generally minimize the expected error over
$p(\xi)$.

For evaluation, the velocity command also defines a reference trajectory. Integrating it
from the pose $(\mathbf{p}_0,\theta_0)$ at the start of the evaluation window gives
\begin{equation}
\label{eq:reference}
\theta^{\mathrm{r}}_t = \theta_0 + \int_0^{t}\! \cmdwz(s) \,\mathrm{d}s,
\qquad
\mathbf{p}^{\mathrm{r}}_t = \mathbf{p}_0 + \int_0^{t}\! \cmdvx(s)\, \mathbf{e}(\theta^{\mathrm{r}}_s) \,\mathrm{d}s,
\end{equation}
where $\mathbf{e}(\theta)=(\cos\theta,\,\sin\theta)^{\top}$. The trajectory error at step $t$
is $\lVert \mathbf{p}_t - \mathbf{p}^{\mathrm{r}}_t \rVert$, the distance between the
achieved and reference positions at the same instant.

The two errors are related by integration. A persistent velocity error produces a position
deviation that grows over the evaluation interval. The objective in \eqref{eq:objective} is
stated on velocity because position is not measured onboard. The results report position
error as the external trajectory measure.

\subsection{Nominal Controller and Actuation Plant}
\label{subsec:plant}

Let $b$ denote the track width and $r_0$ the nominal wheel radius. The nominal
differential-drive mapping converts a velocity command into left and right wheel targets,
\begin{equation}
\label{eq:nominal-kinematics}
v_{\ell} = \cmdvx - \tfrac{b}{2}\,\cmdwz, \quad
v_{r} = \cmdvx + \tfrac{b}{2}\,\cmdwz, \quad
\phi_{\{\ell,r\}} = \frac{v_{\{\ell,r\}}}{r_0}.
\end{equation}

The actuation model maps a wheel target $\phi^{\mathrm{tgt}}$ to an achieved wheel speed.
The target is first normalized to a pulse-width-modulation (PWM) duty,
$p=\phi^{\mathrm{tgt}}/\omega_{\max}$, where $\omega_{\max}$ is the maximum motor speed.
The right motor has the gain-and-offset asymmetry $\beta(\cdot)$,
\begin{equation}
\label{eq:motor-bias}
\beta(p) = \operatorname{sgn}(p)\!\left[\,|p| +
\begin{cases}
c_{\text{lo}}\,(|p| - \tfrac{1}{2}), & |p| \le \tfrac{1}{2},\\[2pt]
c_{\text{hi}}\,(|p| - \tfrac{1}{2}), & |p| > \tfrac{1}{2},
\end{cases}\right]
\end{equation}
where $c_{\text{lo}}>c_{\text{hi}}>0$. The asymmetry is applied to the duty magnitude
before its sign is restored; the left motor uses $p_{\ell}$ unchanged. The deadband
function
\begin{equation}
\label{eq:deadband}
D(p) =
\begin{cases}
0, & |p| < \delta,\\
\operatorname{clamp}(p,\,-1,\,1), & |p| \ge \delta
\end{cases}
\end{equation}
models the threshold $\delta$ below which the wheel does not turn and the saturation of
the duty range. The achieved wheel speeds are
$\hat{\phi}_{\ell}=\omega_{\max}D(p_{\ell})$ and
$\hat{\phi}_{r}=\omega_{\max}D\!\big(\beta(p_r)\big)$.

Wheel--ground contact is represented by the traction factors
$\mu_{\{\ell,r\}}\in(0,1]$, which give the fraction of each wheel speed transmitted to the
ground. Unequal traction accounts for left--right differences in wheel wear, surface
condition, or contact pressure. The model also includes a flexed wheel whose changing
effective rolling radius and contact geometry produce wheel wobble during motion. This effect
is represented through simulator contact dynamics rather than an additional identified
component of $\xi$. The wheel-geometry scale acts on the right wheel alone, so the effective
rolling radii are $r_{\ell}=r_0$ and $r_r(\xi)=\rho(\xi)\,r_0$, and the achieved velocity is
\begin{equation}
\label{eq:forward-kinematics}
\begin{aligned}
\hat{\cmdvx} &= \tfrac{1}{2}\big(\mu_{\ell}r_{\ell}\hat{\phi}_{\ell} + \mu_{r}r_r(\xi)\hat{\phi}_{r}\big),\\
\hat{\cmdwz} &= \frac{s_r}{b}\big(\mu_{r}r_r(\xi)\hat{\phi}_{r} - \mu_{\ell}r_{\ell}\hat{\phi}_{\ell}\big),
\end{aligned}
\end{equation}
where $s_r\in\{-1,+1\}$ is the right-wheel mounting sign. A robot with $\rho(\xi)\neq 1$ has
unequal wheel radii, so equal wheel speeds no longer produce straight motion. On the modeled platform, $s_r=-1$: increasing the right-wheel duty lowers
the measured yaw rate, although it does not reverse the forward response.

The wheel-geometry scale $\rho(\xi)$ varies across robots. It changes the right wheel's
effective rolling radius, contact geometry, and wheel-speed demand at a specified body
velocity, and leaves the left wheel at $r_0$. Motor
asymmetry, deadband, traction imbalance, flex-induced wheel wobble, and the mounting sign are
modeled as platform-level properties shared across robots. These fixed effects act on the
geometry-dependent wheel response and together determine how achieved velocity departs from
the nominal mapping.

\subsection{Effect of Hardware Variation on Nominal Control}
\label{subsec:deficiency}

Consider the nominal controller without a learned correction at a fixed forward speed.
On the linear branch of \eqref{eq:motor-bias}, the right-wheel duty is
\begin{equation}
\beta(p_r)=(1+c_{\text{lo}})p_r-\tfrac{1}{2}c_{\text{lo}}.
\end{equation}
The second term is a fixed offset that does not depend on the velocity command. At the fixed forward speed, its magnitude is comparable to the wheel differential produced by a
moderate yaw command
through \eqref{eq:nominal-kinematics}. The motor offset can therefore dominate the steering
input.

The actuation model then has two implications. First, a zero yaw command can produce a
persistent turn because the motor offset, together with unequal traction and the unequal wheel
radii of \eqref{eq:forward-kinematics}, creates a left--right difference in ground speed.
Second, reducing the biased-wheel duty can move it below the deadband threshold $\delta$,
where the wheel stops and the yaw response changes discontinuously. The signed offset also
makes the two turn directions different: one moves the biased duty toward the deadband and
the other moves it away. Flex-induced wheel wobble adds a time-varying rolling-radius and
contact perturbation to this systematic response. The nominal yaw response is therefore
neither centered on nor monotone in the commanded yaw rate.

A kinematic re-parameterization identifies one fixed set of values for an individual
robot. It cannot represent the command-dependent motor asymmetry or the discontinuous
deadband in the actuation path, and it requires a separate calibration for every robot. The
nominal mapping therefore requires a correction that varies with the command and measured
response. The residual controller of \cref{sec:method} applies this correction at the
wheel-target level.

\section{Method}
\label{sec:method}

\begin{figure*}[t]
\centering
\includegraphics[width=0.88\textwidth]{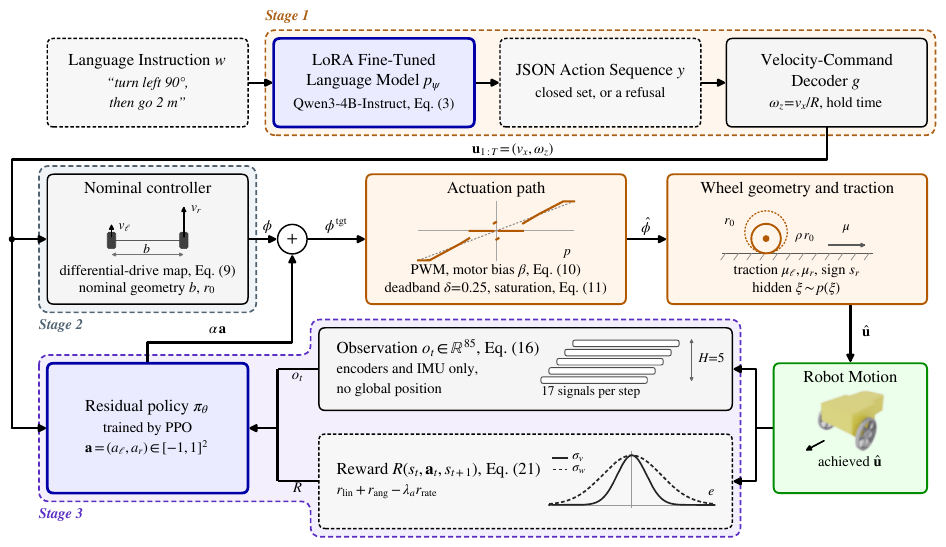}
\caption{\methodname{} pipeline. Stage~1 maps a natural-language instruction $w$ to a velocity-command sequence $\mathbf{u}_{1:T}$ through a language model fine-tuned with LoRA and a deterministic decoder. Stage~2 maps each command to nominal wheel targets through the differential-drive kinematics. Stage~3 uses wheel-encoder readings and proprioceptive state estimates to correct those targets with a residual policy. Robot-specific wheel geometry is unmeasured; shared traction and actuation characteristics affect the realized motion. The reward is used during training only.}
\label{fig:pipeline}
\end{figure*}

This section presents the three-stage \methodname{} framework. Stage~1 converts a
free-form instruction into a velocity-command sequence. Stage~2 maps each velocity command
to nominal wheel targets through the known differential-drive kinematics. Stage~3 uses
residual reinforcement learning to correct those targets from onboard motion. The residual
decision process is modeled as a partially observable Markov decision process (POMDP), and
domain-randomized training learns one policy across a distribution of robots.
\Cref{fig:pipeline} shows how the three stages connect.

\subsection{Stage 1: Natural-Language Command Interface}
\label{subsec:llm}

We use a learned parser and a deterministic decoder to implement the natural-language command
interface. The parser maps a free-form instruction to a structured action sequence, and the
decoder converts that sequence into the velocity-command sequence used by the control
stages. An upstream planner can provide a velocity-command sequence directly, so the control
stages receive human and planner commands in the same form.

We fine-tune a pretrained instruction-tuned language model with low-rank adaptation (LoRA) on
its attention and feed-forward projections. Fewer than one percent of the model parameters
are trained. The training configuration is given in \cref{subsec:llm-setup}.

The fine-tuned parser returns a JSON action sequence drawn from the closed set
\{\texttt{forward}, \texttt{backward}, \texttt{turn}, \texttt{wait}, \texttt{stop},
\texttt{unknown}\}. Each
action retains the magnitude and unit stated in the instruction. A translation therefore
retains a distance or duration, and a turn retains its direction with a stated angle or arc
length. The command schema uses fixed fallbacks only for optional fields, including the
nominal forward speed when no speed qualifier is stated. For example, a curve with a stated
arc length but no angular extent uses the standard half-turn convention, whereas an omitted
turn radius uses a fixed default. An unsupported request or an instruction that omits a
required magnitude returns \texttt{unknown} with a reason.

After parsing, the deterministic decoder performs the remaining numerical operations. It
converts units, derives geometric quantities from stated and fallback values, computes the yaw
rate $\omega=v/R$, and assigns each action a hold duration. It then forms a piecewise-constant
velocity-command sequence $(v_x,\omega_z)$ at the control rate using the REP-103 sign
convention, in which a left turn has positive yaw rate. The language model interprets
the instruction, and the decoder produces an inspectable velocity-command sequence.

\Cref{tab:llm-example} illustrates the division of responsibility between the parser and
the decoder. The parser retains the stated turn angle, turn direction, and distance, and its
schema supplies fixed values for the omitted speed qualifier and turn radius. The decoder
converts the stated units and derives the yaw rate and duration of each phase.

\begin{table*}[t]
\centering
\caption{Example of the natural-language command interface. The parser retains the stated
turn angle, turn direction, and distance, and uses fixed defaults for the omitted speed
qualifier and turn radius. The decoder calculates $\omega_z=v_x/R$ and the duration of each
phase. Every turn is an arc executed at the commanded forward speed.}
\label{tab:llm-example}
\footnotesize
\begin{tabular}{@{}p{0.155\textwidth}@{\hspace{6pt}}p{0.82\textwidth}@{}}
\toprule
Instruction & \texttt{Turn left 90 degrees, then go forward 2 meters.} \\
\midrule
Parsed action sequence &
\texttt{[\{"step": 1, "action": "turn",} \newline
\texttt{~~"parameters": \{"angle": 90.0, "angle\_unit": "degrees", "direction": "left",} \newline
\texttt{~~~"radius": 1.0, "radius\_unit": "meters"\}, "linear\_speed": 0.5\},} \newline
\texttt{~\{"step": 2, "action": "forward",} \newline
\texttt{~~"parameters": \{"distance": 2.0, "distance\_unit": "meters"\}, "linear\_speed": 0.5\}]} \\
\midrule
Decoded velocity-command &
phase 1: $v_x=\SI{0.5}{\meter\per\second}$, $\omega_z=\SI{0.500}{\radian\per\second}$,
held \SI{3.142}{\second} \newline
phase 2: $v_x=\SI{0.5}{\meter\per\second}$, $\omega_z=\SI{0}{\radian\per\second}$,
held \SI{4.000}{\second} \\
\bottomrule
\end{tabular}
\end{table*}

Writing $f_{\psi}$ for greedy decoding of the parser and $g$ for the deterministic
decoder, the language stage is
\begin{equation}
\label{eq:pipeline}
\begin{split}
y &= f_{\psi}(w), \\
\cmd_{1:T} &= g(y).
\end{split}
\end{equation}

\subsection{Stage 2: Nominal Differential-Drive Controller}
\label{subsec:nominal-stage}

We retain the nominal differential-drive mapping to convert each decoded velocity command
$\cmd_t$ to the left and right nominal wheel targets $\phi^{\mathrm{nom}}_{\ell,t}$ and
$\phi^{\mathrm{nom}}_{r,t}$ through \cref{eq:nominal-kinematics}. The mapping provides a
common wheel-target baseline for all robots. It uses nominal geometry and no per-robot
physical measurement, so it does not remove the hardware-induced discrepancy characterized
in \cref{subsec:deficiency}.

\subsection{Stage 3: Residual Reinforcement Learning}
\label{subsec:residual-rl}

The residual-RL stage uses onboard motion to correct the hardware-induced discrepancy in the
nominal wheel-target mapping.

\subsubsection{POMDP Formulation}
\label{subsec:pomdp-formulation}

To formulate cross-robot velocity-command tracking, we define the POMDP
$(\mathcal{S},\mathcal{A},P,R,\Omega,O,\gamma)$. At step $t$, the state $s_t$ contains the
robot motion state and robot-specific parameter vector $\xi$. The parameter vector remains
fixed during an episode and determines the robot-specific transition dynamics, but it is not
supplied to the policy. The hidden vector $\xi$ therefore makes the residual-control decision
process partially observable. For cross-robot tracking, the policy acts from onboard motion
measurements and the current velocity command, applies a residual correction to nominal wheel
targets, and receives a reward for velocity tracking and smooth corrective actions. The
transition is determined by motor actuation and wheel--ground contact.

The discount factor is $\gamma=0.99$ at the \SI{25}{\hertz} control rate, giving an effective
horizon of approximately \SI{4}{\second}. This horizon links a residual applied at the wheel
targets to the heading drift that develops over subsequent control steps, rather than only to
the instantaneous velocity error.

\subsubsection{Observation Space}
\label{subsec:observation}

To represent the information available for residual control, we define a per-step measurement
$\mathbf{y}_t\in\mathbb{R}^{17}$ and a fixed-length policy observation
$o_t\in\mathbb{R}^{85}$. The representation captures the instantaneous response to the wheel
targets and its recent temporal evolution under previous corrections.

At time $t$, the per-step measurement is
\begin{equation}
\label{eq:obs-step}
\mathbf{y}_t=\big[\,\hat{\phi}_{\ell,t},\; \hat{\phi}_{r,t},\; \hat{\mathbf{v}}_t,\;
\hat{\boldsymbol{\omega}}_t,\; \mathbf{g}_t,\; \residual_{t-1},\; \mathbf{c}_t,\; I_t \,\big]^{\top}
\in \mathbb{R}^{17},
\end{equation}
where $\hat{\phi}_{\{\ell,r\},t}$ are the measured wheel speeds, and
$\hat{\mathbf{v}}_t$, $\hat{\boldsymbol{\omega}}_t$, and $\mathbf{g}_t$ are proprioceptive
state estimates of body linear velocity, body angular velocity, and projected gravity,
respectively. On a physical robot, wheel-encoder and IMU measurements can provide such state
estimates. The velocity command contains the forward speed and yaw rate, but the simulator
stores it as $\mathbf{c}_t=(v_{x,t},0,\omega_{z,t})^{\top}$; the middle channel represents
lateral velocity and is fixed at zero. Together, the wheel speeds and proprioceptive state
estimates describe the response to the wheel targets. The previous residual
$\residual_{t-1}$ identifies the correction associated with the most recent response and also
enters the action-rate penalty. Finally, $I_t$ accumulates yaw-rate error and captures
persistent heading error that instantaneous motion signals do not capture.

To incorporate temporal context, the policy receives the $H=5$ most recent measurements. A
single measurement cannot distinguish wheel-geometry variation, motor asymmetry, traction
imbalance, and flex-induced wheel wobble, because each can produce a similar instantaneous
deviation. The resulting observation is
\begin{equation}
\label{eq:obs}
o_t=\big[\,\mathbf{y}_t,\; \mathbf{y}_{t-1},\; \dots,\; \mathbf{y}_{t-H+1}\,\big]^{\top}
\in \mathbb{R}^{85}.
\end{equation}
\Cref{tab:obs} summarizes the per-step measurement components.

\begin{table}[t]
\centering
\caption{Observation composition (per control step). The seventeen features are stacked
over $H=5$ steps to form the $85$-dimensional policy input.}
\label{tab:obs}
\begin{tabular}{@{}llc@{}}
\toprule
Term & Signal or representation & Dim. \\
\midrule
Wheel velocities        & encoder readings                         & 2 \\
Body linear velocity    & proprioceptive state estimate            & 3 \\
Body angular velocity   & proprioceptive state estimate            & 3 \\
Projected gravity       & proprioceptive state estimate            & 3 \\
Last action             & previous residual                        & 2 \\
Command encoding        & $[v_x,0,\omega_z]^{\top}$ simulator representation & 3 \\
Yaw-rate drift integral & accumulated heading error                & 1 \\
\midrule
\multicolumn{2}{@{}l}{Total per step}                            & 17 \\
\bottomrule
\end{tabular}
\end{table}

Each yaw-rate policy episode begins with an excitation window of
$T_{\mathrm{exc}}=50$ steps, or \SI{2.0}{\second}, at the fixed forward speed and zero yaw
rate. The excitation neither estimates nor stores
robot-specific parameters. Under these conditions, wheel-geometry variation appears as a
forward-speed error, motor asymmetry or traction imbalance as heading drift, and flex-induced
wheel wobble as periodic angular variation. The resulting measurements populate the
observation history and drift accumulator before the reference velocity command begins.

\subsubsection{Action Space}
\label{subsec:action}
\label{subsec:architecture}

We define a continuous action space $\mathcal{A}=[-1,1]^2$ for corrections to the nominal
left and right wheel targets. At control step $t$, the policy $\policy$ outputs
$\residual_t=(a_{\ell,t},a_{r,t})$. The fixed scale $\alpha$ converts this normalized action to a
wheel-speed correction in the same units as the nominal wheel-angular targets. The resulting
targets are
\begin{equation}
\label{eq:residual-injection}
\phi^{\mathrm{tgt}}_{\{\ell,r\},t} =
\phi^{\mathrm{nom}}_{\{\ell,r\},t} + \alpha a_{\{\ell,r\},t}.
\end{equation}
The nominal mapping and learned residual therefore reach the robot through the same
wheel-target interface. Setting $\residual_t=0$ recovers the nominal mapping of
\eqref{eq:nominal-kinematics}.

The residual scale $\alpha$ is selected from the largest wheel-speed correction required over
the training range. At the commanded forward speed of \SI{0.5}{\meter\per\second}, the
nominal wheel target is $\cmdvx/r_0=\SI{12.5}{\radian\per\second}$. The $0.8$ and $1.2$
wheel-geometry variants require \SI{15.63}{\radian\per\second} and
\SI{10.42}{\radian\per\second}, respectively. The corresponding corrections are $+3.13$ and
$-2.08$\,\si{\radian\per\second}. We set $\alpha=3.5$ to cover this range with allowance for
motor asymmetry and deadband while keeping the learned correction below the full
wheel-command range.

\subsubsection{Reward Function}
\label{subsec:reward}

The reward function $R(s_t,\residual_t,s_{t+1})$ encodes the velocity-command tracking
objective using onboard signals. It combines forward-speed tracking, yaw-rate tracking with
recovery of accumulated heading drift, and a penalty on changes in the residual action.
Neither the reward nor the policy uses global position.

Let $e_v$ denote the error between the commanded and achieved forward speeds. The accumulated
yaw-rate error is
\begin{equation}
\label{eq:drift}
I_t = \sum_{k \le t} \big(\omega_{z,k} - \hat{\omega}_{z,k}\big)\,\Delta t,
\end{equation}
and is reset at the start of each episode. The yaw-rate term evaluates the corrected target
\begin{equation}
\label{eq:corrective-target}
\tilde{\omega}_{z,t} = \omega_{z,t} + \frac{I_t}{T_{\mathrm{rec}}},
\end{equation}
which distributes recovery of accumulated heading error over the fixed horizon
$T_{\mathrm{rec}}$. The reward components are
\begin{equation}
\label{eq:reward-terms}
\begin{split}
r_{\mathrm{lin}}(s_t,\residual_t,s_{t+1}) &=
  \exp\!\Big(\!-\frac{e_v^2}{\sigma_v^2}\Big), \\[4pt]
r_{\mathrm{ang}}(s_t,\residual_t,s_{t+1}) &=
  \exp\!\Big(\!-\frac{(\tilde{\omega}_{z,t} - \hat{\omega}_{z,t})^2}{\sigma_w^2}\Big), \\[4pt]
r_{\mathrm{rate}}(s_t,\residual_t,s_{t+1}) &=
  \big\lVert \residual_t - \residual_{t-1} \big\rVert_1,
\end{split}
\end{equation}
where $\sigma_v$ and $\sigma_w$ set the forward-speed and yaw-rate tracking tolerances.
Each tracking term lies in $[0,1]$ and is maximized at zero error. The total reward is
\begin{equation}
\label{eq:reward}
R(s_t,\residual_t,s_{t+1}) =
r_{\mathrm{lin}} + r_{\mathrm{ang}} - \lambda_a\, r_{\mathrm{rate}},
\end{equation}
where $\lambda_a$ weights the residual-action-rate penalty and limits changes beyond the
actuator bandwidth.

\subsubsection{Transition Dynamics}
\label{subsec:transition}

The transition function $P(s_{t+1}\mid s_t,\residual_t)$ describes how a residual correction
changes the subsequent robot motion. The corrected wheel targets of
\eqref{eq:residual-injection} pass through the motor asymmetry of \eqref{eq:motor-bias} and
the deadband of \eqref{eq:deadband}, which determine the achieved wheel speeds.
Wheel--ground contact and the effective rolling radii then map those wheel speeds to the
achieved body velocity through \eqref{eq:forward-kinematics}.

The robot-specific parameter $\xi$ enters the transition through the effective wheel-geometry
scale $\rho(\xi)$, which sets the geometry of the right wheel. The same nominal targets and
residual correction therefore produce different state transitions on robots with different
$\xi$. Isaac Sim evaluates these contact-dependent transitions with the PhysX physics engine
during policy training.

\subsubsection{Training Under Domain Randomization}
\label{subsec:dr}

To train the policy over robot-specific transitions, domain randomization draws $\xi$ from
$p(\xi)$ at the start of every episode. The
randomized quantity is the effective wheel-geometry scale: each parallel environment receives
a variant from a discrete training set spanning $\pm20\%$ about the nominal geometry. Motor
asymmetry, deadband, traction imbalance, and flex-induced wheel wobble remain fixed because
they represent shared platform characteristics rather than per-robot variation. Two variants
are withheld from this training set for the reported case studies, as specified in
\cref{sec:setup}.

The policy and value function are two-hidden-layer multilayer perceptrons with $32$ units
per layer and ELU activations. The policy head defines a Gaussian distribution over the
two-dimensional residual, and the value head is scalar. Observations and returns are
standardized during training. PPO optimizes the policy with a KL-adaptive learning rate.
Training uses $100$ parallel environments for a fixed budget of $2\times10^5$ policy steps.
\Cref{tab:hparams} lists the plant constants and training settings.

\begin{table}[t]
\centering
\caption{Main plant constants and training settings.}
\label{tab:hparams}
\begin{tabular}{@{}lll@{}}
\toprule
\multicolumn{2}{@{}l}{Parameter} & Value \\
\midrule
\multicolumn{3}{@{}l}{\emph{Plant}}\\
Wheel radius (nominal) & $r_0$                 & \SI{0.040}{\meter} \\
Track width            & $b$                   & \SI{0.132}{\meter} \\
Max.\ motor speed      & $\omega_{\max}$       & \SI{31.25}{\radian\per\second} \\
Deadband threshold     & $\delta$              & 0.25 \\
\midrule
\multicolumn{3}{@{}l}{\emph{Controller}}\\
Residual scale         & $\alpha$              & 3.5 \\
Control rate           & $1/\Delta t$          & \SI{25}{\hertz} \\
Observation history    & $H$                   & 5 \\
\midrule
\multicolumn{3}{@{}l}{\emph{Reward}}\\
Linear tolerance       & $\sigma_v$            & \SI{0.25}{\meter\per\second} \\
Angular tolerance      & $\sigma_w$            & \SI{0.5}{\radian\per\second} \\
Drift-recovery horizon & $T_{\mathrm{rec}}$    & \SI{2.0}{\second} \\
Action-rate weight     & $\lambda_a$           & 0.05 \\
\midrule
\multicolumn{3}{@{}l}{\emph{Training}}\\
Discount               & $\gamma$              & 0.99 \\
Policy and value network &                     & $[32,32]$, ELU \\
Training budget        &                       & $2\times10^{5}$ steps \\
\bottomrule
\end{tabular}
\end{table}

\section{Experimental Setup}
\label{sec:setup}

This section defines the evaluation of the language and control stages of the \methodname{} framework at their
shared velocity-command interface. The language stage is evaluated by its conversion of an
instruction into an executable velocity-command sequence, and the control stage by its
tracking of that sequence across physically distinct robots.

\subsection{Natural-Language Command Interface}
\label{subsec:llm-setup}

The natural-language parser is based on \mbox{Qwen3-4B-Instruct}, a four-billion-parameter
instruction-tuned
language model~\cite{yang2025qwen3}, and is fine-tuned with low-rank adaptation (LoRA). The
fine-tuning set contains $252$ instruction/JSON pairs covering supported commands,
measurement-unit variations, multi-clause instructions, and refusal cases. Of these, $230$
pairs are used for training and $22$ are held out. The held-out pairs contain single-clause
instructions only, so multi-clause behavior is evaluated separately. Fine-tuning runs for four
epochs. \Cref{tab:llm} summarizes the front-end configuration.

The language-model baselines use the same base model without fine-tuning. Zero-shot prompting
receives only the shared system prompt, whereas eight-shot prompting also receives eight
in-context examples. All configurations use greedy decoding. This comparison evaluates
whether fine-tuning improves structured action parsing and rejection of unsupported or
underspecified instructions beyond prompt-based conditioning.

Language-model evaluation uses three test sets: the $22$ held-out instructions with reference
parses, a $40$-instruction multi-clause suite, and a $225$-instruction refusal suite. The
held-out and refusal suites evaluate all three configurations, whereas the multi-clause suite
evaluates the fine-tuned parser only. The multi-clause and refusal suites are disjoint from the fine-tuning set. The refusal
suite contains $180$ instructions that omit a required magnitude, name a destination that the
command interface cannot resolve, or request an unsupported capability. It also contains $45$
fully specified control instructions.

For evaluation, outputs are normalized to remove differences in parameter layout and
measurement-unit abbreviations, so equivalent formatting does not affect the comparison. The reported measures
are schema validity, action-sequence accuracy, and executable velocity-command-sequence
accuracy. Executable velocity-command-sequence accuracy is the primary measure because it measures
whether a parsed output yields a velocity-command sequence that the control stage can execute.
For the refusal suite, each output is classified as a refusal, an invented magnitude, or an
unusable output that the decoder cannot execute.

\begin{table}[t]
\centering
\caption{Natural-language front-end configuration.}
\label{tab:llm}
\begin{tabular}{@{}ll@{}}
\toprule
Setting & Value \\
\midrule
Base model           & Qwen3-4B-Instruct (4.0\,B params) \\
Adaptation           & LoRA, rank $r = 16$, $\alpha_r = 32$, \\
                     & attention and MLP projections \\
Trainable parameters & $33.0$\,M ($0.81\%$) \\
Fine-tuning data     & $252$ instruction/JSON pairs, $230/22$ split \\
Decoding             & greedy \\
\bottomrule
\end{tabular}
\end{table}

\subsection{Simulation Environment and Training Configuration}
\label{subsec:variants}

Control-policy training represents robot-to-robot variation through an effective wheel-geometry
scale applied to the right wheel. Five variants spanning a $\pm20\%$ range about nominal are
used for training, and the interleaved $0.95$ and $1.05$ variants are withheld for evaluation
(\cref{tab:variants}). The scaling changes the right wheel's effective rolling radius, width,
contact geometry, and wheel-speed demand at a given body velocity, while the left wheel remains
unchanged. Each evaluation variant lies between two training variants and does not coincide with
either one, so the split evaluates interpolation across the modeled range.

\begin{figure}[t]
\centering
\includegraphics[width=\columnwidth]{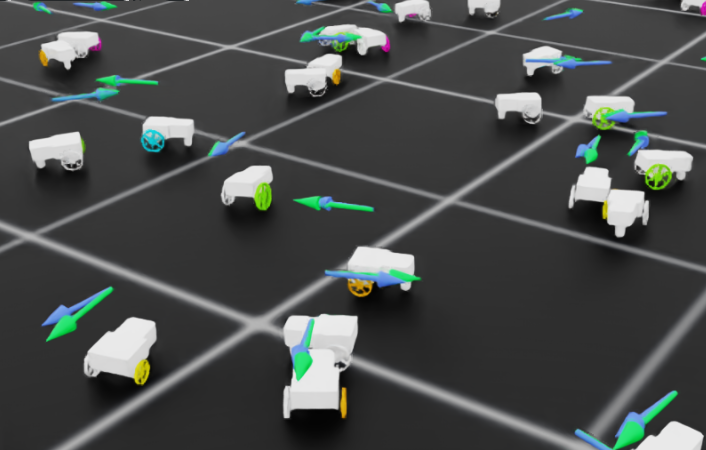}
\caption{Isaac Sim training scene showing a subset of the $100$ parallel environments. Each
robot is assigned a wheel-geometry variant at spawn. Green and blue arrows denote the
commanded and achieved velocities, respectively.}
\label{fig:sim}
\end{figure}

Control-policy training uses Isaac Sim with the PhysX physics engine across $100$ parallel
environments spaced \SI{1}{\meter} apart. Each robot is assigned a wheel-geometry variant at
initialization, so each rollout batch spans the training range rather than a single robot.
\Cref{fig:sim} shows the parallel training scene. Motor asymmetry $\beta$, deadband $D$, traction imbalance $\mu_{\ell} \neq \mu_{r}$,
flex-induced wheel wobble, and the mounting sign remain fixed across variants as shared platform
characteristics. Distinct wheel-contact materials yield the traction imbalance, and wheel flex
produces a time-varying perturbation of the effective rolling radius and contact during motion.
The evaluation therefore measures robustness across the modeled wheel-geometry range rather
than adaptation to hardware conditions outside that range.

\begin{table}[t]
\centering
\caption{Effective wheel-geometry scale variants. The two withheld evaluation variants
interleave the five training variants.}
\label{tab:variants}
\begin{tabular}{@{}ll@{}}
\toprule
Split & Wheel-geometry scale \\
\midrule
Training (5)          & $0.80,\; 0.90,\; 1.00,\; 1.10,\; 1.20$ \\
Withheld evaluation (2) & $0.95,\; 1.05$ \\
\bottomrule
\end{tabular}
\end{table}

The two command families use separate residual policies. The straight-line policy is rewarded
for commanded forward-speed tracking and heading regulation, and observes the command together
with heading. The yaw-rate policy is rewarded for commanded forward-speed and
yaw-rate tracking, and observes the command together with the drift accumulator of
\eqref{eq:drift}. Both policies are trained with PPO for $2 \times 10^5$ steps under the
wheel-geometry randomization described above. Case Study~1 uses the straight-line policy,
whereas Case Studies~2 and~3 use the yaw-rate policy.

\subsection{Baseline Controllers}
\label{subsec:baselines}

The three baseline controllers distinguish the roles of feedback correction, learned
correction, and the nominal kinematic map. \Cref{tab:baselines} summarizes the controllers;
their common evaluation conditions and tuning protocol are defined in \cref{subsec:protocol}.

\subsubsection{Nominal Controller}
\label{subsec:b0}

The nominal baseline uses the differential-drive controller of \eqref{eq:nominal-kinematics}
with the residual disabled, $\residual = 0$. It applies no feedback correction. Its
feedforward includes the yaw-sign constant $s_r$ of \eqref{eq:forward-kinematics}, which
aligns the kinematic convention with the platform's measured yaw response. Its tracking
error therefore quantifies the hardware discrepancy not represented by the nominal mapping, as
analyzed in \cref{subsec:deficiency}.

\subsubsection{Classical PID Residual}
\label{subsec:b4}

The PID baseline replaces the learned residual with error feedback at the same wheel-residual
interface. It uses the command, measured forward speed and yaw rate, and the drift accumulator,
a subset of the residual policy observation. A common-mode loop controls
forward speed and a differential loop controls yaw rate. With $e_v = \cmdvx - \hat{\cmdvx}$,
$e_\omega = \cmdwz - \hat{\cmdwz}$, and the drift integral $I_t$ of \eqref{eq:drift},
\begin{align}
\label{eq:pid-v}
u_v &= k^v_p\, e_v + k^v_i\!\!\int\! e_v + k^v_d\, \dot{e}_v, \\
\label{eq:pid-w}
u_\omega &= k^\omega_p\, e_\omega + k^\omega_i\, I_t + k^\omega_d\, \dot{e}_\omega,
\end{align}
where derivative terms are low-pass filtered and integral terms are clamped for anti-windup.
The loop outputs are converted to a wheel residual and limited by $a_{\max}$,
\begin{equation}
\label{eq:pid-residual}
\residual = \operatorname{clamp}\!\left(
\frac{1}{\alpha\, r_0}
\begin{bmatrix} u_v - s_r\, u_\omega\, b/2 \\[2pt] u_v + s_r\, u_\omega\, b/2 \end{bmatrix},
\; -a_{\max},\; a_{\max} \right),
\end{equation}
where $s_r$ is the yaw-sign constant of \cref{subsec:plant}. In Case Study~1, the drift
accumulator is replaced by measured heading, which the straight-line controller regulates to
zero.

The yaw loop includes $s_r$ because the measured yaw response is inverted relative to the
textbook differential-drive convention. The textbook sign would turn negative yaw feedback
into positive feedback, so nonzero yaw gains diverge. The residual limit $a_{\max}$ is
searched with the PID coefficients because the deadband of \eqref{eq:deadband} makes the
permitted correction range part of the controller behavior. Grid search selects all PID
parameters by cumulative reward, the same objective used to train the policy. Path error is not
used for selection because it can favor a rotation-in-place trajectory that approaches the
reference arc while turning in the wrong direction.

\subsubsection{Pure Reinforcement Learning}
\label{subsec:b3}

The pure RL baseline removes the nominal controller and commands the wheel targets
directly, $\phi^{\mathrm{tgt}}_{\{\ell,r\}} = \alpha_{\text{pure}}\, a_{\{\ell,r\}}$. It uses the
same observation (\cref{tab:obs}), reward \eqref{eq:reward}, network, training budget of
$2 \times 10^5$ steps, and domain randomization as the residual policy. The action scale
$\alpha_{\text{pure}}$ equals the maximum motor speed so the policy spans the full wheel-command
range. This comparison tests the effect of retaining the nominal kinematic map under matched
learning conditions.

\begin{table}[t]
\centering
\caption{Baseline comparison. Both learned controllers are trained by PPO for the same
number of steps under the same domain randomization, so the last two rows differ only in
whether the nominal map is retained. The PID is tuned once for each case study and evaluated
with fixed gains within that case study; the learned policies use fixed weights at evaluation.}
\label{tab:baselines}
\footnotesize
\setlength{\tabcolsep}{3pt}
\begin{tabular}{@{}lccl@{}}
\toprule
Controller & Nominal map & Learned & Configured by \\
\midrule
Nominal             & retained             & no  & fixed kinematics \\
PID residual        & retained + corrected & no  & \shortstack{one tuning\\per case study} \\
Pure RL          & replaced             & yes & PPO, $2\!\times\!10^5$ steps \\
\methodname{} (proposed) & retained + corrected & yes & PPO, $2\!\times\!10^5$ steps \\
\bottomrule
\end{tabular}
\end{table}

\subsection{Evaluation Protocol and Metrics}
\label{subsec:protocol}

All controllers are evaluated in the same environment with the same actuation plant and
evaluation metrics. A fixed seed gives every controller the same initial poses and command draws. Control runs at \SI{25}{\hertz}. Trials in Case Studies~2 and~3 last \SI{15}{\second},
whereas Case Study~1 trials last \SI{10}{\second}. Within each case study, all controllers
use the same evaluation window.

Each control figure and its accompanying table report the same physics realization. A batch
mean is also computed to verify that the realization shown is representative. Each case study uses one PID gain search at its stated tuning condition. The selected gains
are then frozen across the variants and command profiles reported within that case study,
whereas the residual policy uses fixed weights for every robot and command. For Case Study~2,
a second diagnostic fit at the reverse-turn condition isolates the effect of the tuning
condition; it does not replace the frozen PID baseline in the primary comparison.

Position RMSE is the primary path metric:
\begin{equation}
\label{eq:position-rmse}
\operatorname{RMSE}_{p} =
\sqrt{\frac{1}{N}\sum_{t=1}^{N}\left\lVert\mathbf{p}_t-\mathbf{p}^{\mathrm{r}}_t\right\rVert_2^2},
\end{equation}
where $N$ is the number of control steps in the metric window and
$\mathbf{p}^{\mathrm{r}}_t$ is the reference position from \eqref{eq:reference}, initialized at
the pose at the start of that window. The measure captures both lateral deviation and missed
progress along the path.

For commands with nonzero yaw rate, steady-state yaw-rate bias is the mean
achieved-minus-commanded yaw rate, and yaw-rate fluctuation is its standard deviation.
Bias therefore measures a sustained tracking error, whereas fluctuation measures variation
about that error.

The three case studies use language-derived command profiles for straight, curved, and
sequential motion. Together, they evaluate tracking under persistent yaw bias, directional
actuation asymmetry, and changes in the requested motion. All four controllers are compared by
position RMSE; yaw-rate bias and fluctuation are additionally analyzed for nonzero-yaw
commands.

\section{Results and Analysis}
\label{sec:results}

This section reports the language and control evaluations of the \methodname{} framework at
their shared velocity-command interface. The language evaluation tests whether a free-form
instruction is converted to an executable velocity-command sequence. The control evaluation
tests whether the controllers track those sequences across the two unseen wheel-geometry
variants $0.95$ and $1.05$. Unless stated otherwise, control tables report position RMSE in meters, as defined in
\eqref{eq:position-rmse}. Each control quantity is computed over the evaluation window and physics realization
shown in the corresponding figure.

\subsection{Language Stage Accuracy and Refusal Behavior}
\label{subsec:res-llm}

\begin{figure*}[tb]
\centering
\includegraphics[width=0.70\textwidth]{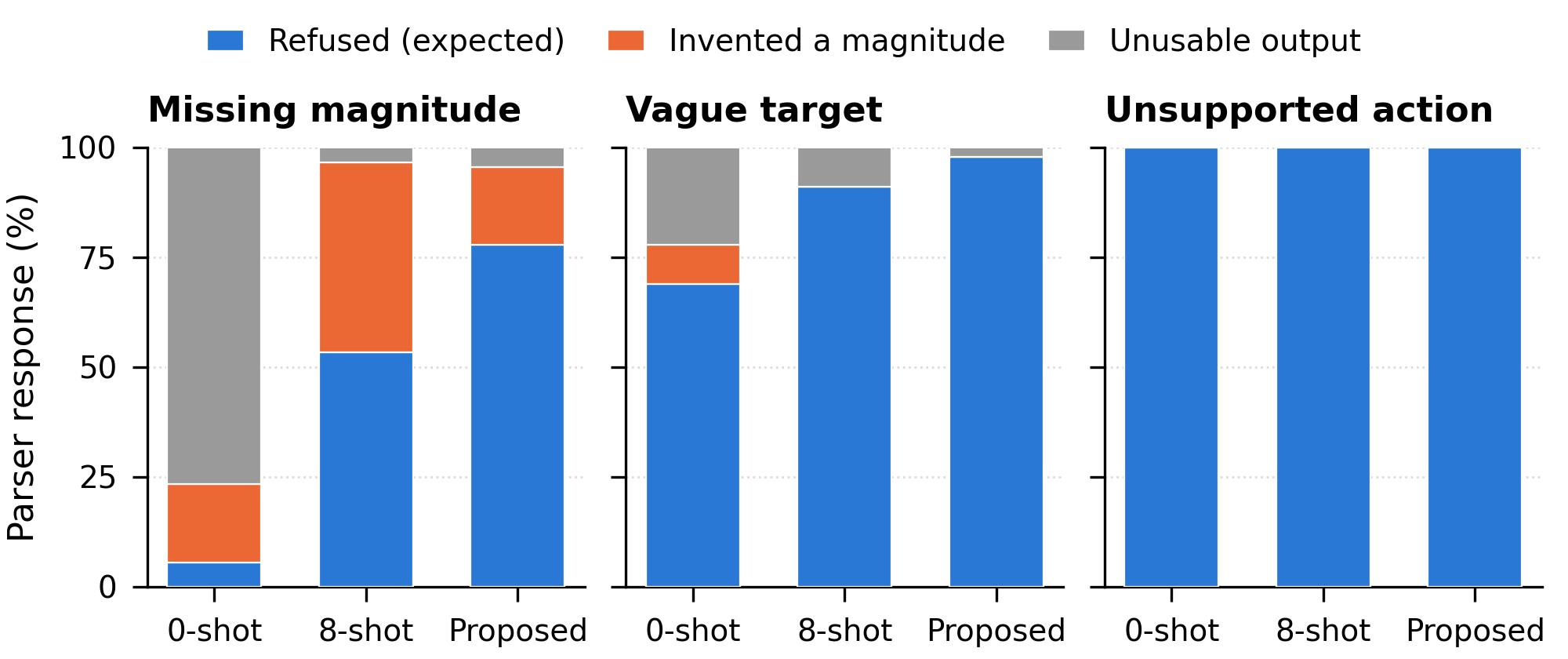}
\caption{Language command-interface behavior on $180$ instructions that cannot be executed as stated.
\emph{Missing magnitude} ($n=90$) requests motion without a distance or duration; \emph{vague
target} ($n=45$) names a destination that the command interface cannot resolve; and
\emph{unsupported action} ($n=45$) requests a capability unavailable on the robot. Each bar
reports one parser's responses for one category. A refusal is the expected response; an invented
magnitude is absent from the instruction; and an unusable output cannot be decoded into a
velocity command.}
\label{fig:llm-refusal}
\end{figure*}

For the language stage, we evaluate whether the language interface converts a free-form
instruction to an executable velocity-command sequence. \Cref{tab:llm-acc} reports parsing accuracy on unseen
instructions, \cref{fig:llm-refusal} reports behavior on instructions that cannot be executed as
written, and \cref{tab:llm-examples} lists representative outputs.

An executable velocity-command sequence is the primary measure because it is the output
supplied to the controller. The fine-tuned parser produces the correct executable sequence for
all $22$ unseen instructions, compared with $54.5\%$ for zero-shot prompting and $90.9\%$
for eight-example prompting. Zero-shot prompting identifies the appropriate action sequence
more often than it returns a conforming schema. Its errors are primarily structural, such as
placing an action in a key rather than a value or nesting a magnitude in an unsupported object.

Multi-clause instructions test whether this behavior persists across several commands. On the
multi-clause test suite of $40$ instructions containing $80$ turns, the fine-tuned parser identifies
the correct turn parameterization, namely the quantities stated by the instruction, for $99\%$
of turns and for $98\%$ when two turn clauses state different quantities.

Some instructions cannot be executed as written because they request an unsupported
capability, name a destination the robot cannot resolve, or omit a required magnitude. All
three parsers refuse every unsupported-capability request. Refusal of unresolvable destinations
increases from $69\%$ to $98\%$ across the three configurations. The largest difference occurs
when a magnitude is omitted: the zero-shot model refuses $6\%$ of these requests, the
eight-example model $53\%$, and the fine-tuned parser $78\%$. The remaining outputs either
invent a magnitude or produce an action the decoder cannot execute. None of the three parsers
refuses any of the $45$ complete control instructions, so the refusals are associated with
missing information rather than applied to complete commands.

\begin{table}[t]
\centering
\caption{Language command-interface parsing accuracy on $22$ unseen instructions, in percent.
\emph{Schema} is the fraction satisfying the command schema, \emph{sequence} is the
fraction whose actions match the reference, and \emph{executable} is the fraction whose
decoded velocity-command sequence matches the reference.}
\label{tab:llm-acc}
\begin{tabular}{@{}lccc@{}}
\toprule
Parser & Schema & Sequence & Executable \\
\midrule
Qwen3-4B, zero-shot      & 45.5         & 54.5         & 54.5 \\
Qwen3-4B, eight examples & 86.4         & 81.8         & 90.9 \\
\methodname{} parser (proposed) & \textbf{100} & \textbf{95.5} & \textbf{100} \\
\bottomrule
\end{tabular}
\end{table}

\begin{table}[t]
\centering
\caption{Representative outputs of the natural-language command interface. Each decoded phase is
(forward speed, yaw rate, hold duration) in \si{\meter\per\second},
\si{\radian\per\second}, and \si{\second}. An instruction that omits a required magnitude,
or that asks for a capability the platform does not have, returns a refusal rather than an
inferred command.}
\label{tab:llm-examples}
\begin{tabular}{@{}p{0.48\columnwidth}p{0.44\columnwidth}@{}}
\toprule
Instruction & Decoded velocity-command \\
\midrule
``Creep back 500 millimeters.'' &
  $(-0.30,\; 0,\; 1.67)$ \\[2pt]
``Wait until the light turns green.'' &
  refused (\texttt{unknown}): no numeric duration \\[2pt]
``Climb the stairs.'' &
  refused (\texttt{unknown}): no vertical motion \\
\bottomrule
\end{tabular}
\end{table}

The following case studies evaluate physical execution of language-derived command sequences.
Each case begins with the user instruction and the decoded velocity-command phases used for
control evaluation. The nominal controller, a tuned PID controller, a pure RL policy, and the
\methodname{} residual policy are evaluated on a common window within each case study.

\subsection{Case Study 1: Straight Line}
\label{subsec:res-straight}

\begin{figure*}[tb]
\centering
\includegraphics[width=0.60\textwidth]{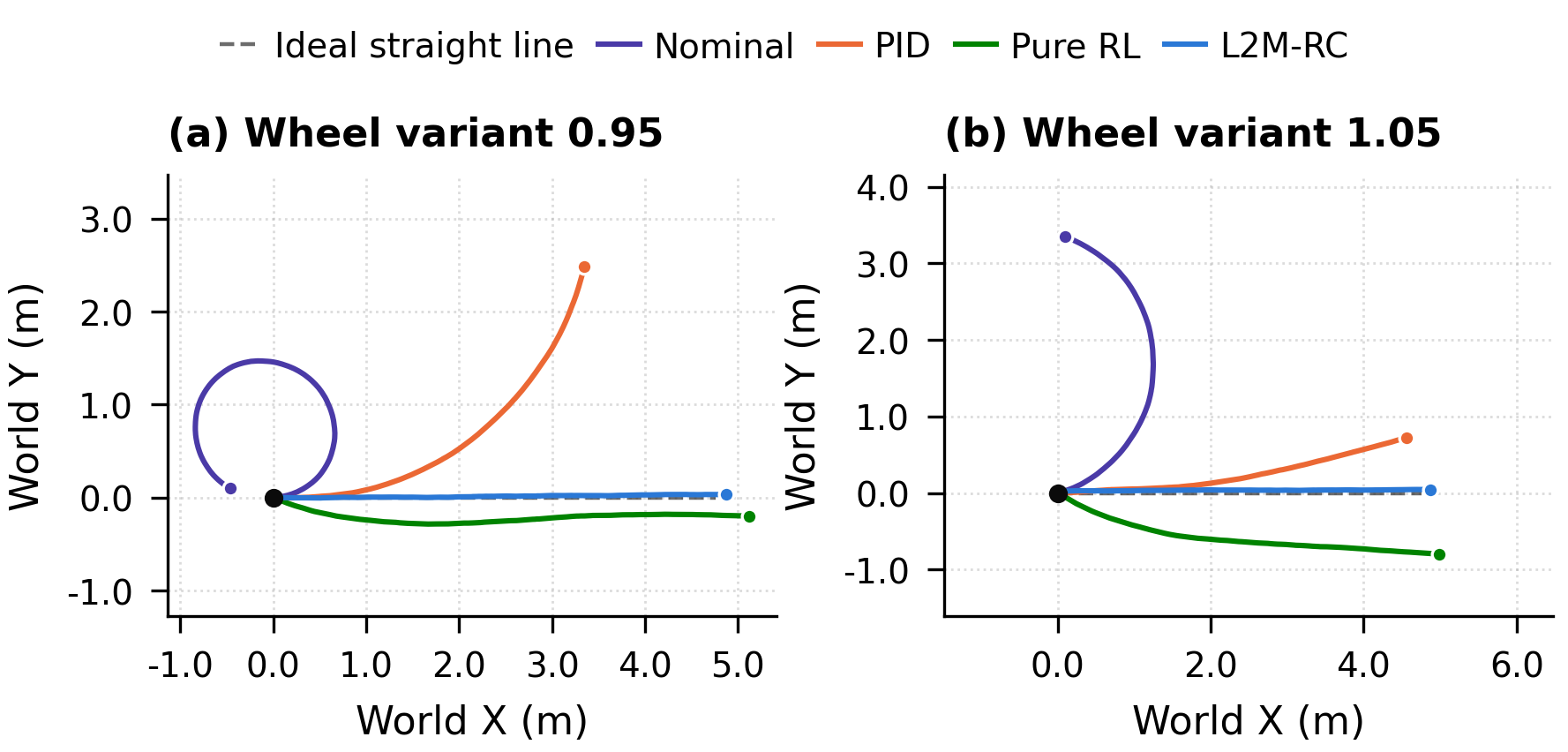}
\caption{Case Study~1 straight-line paths. The dashed trajectory is the time-aligned reference
along world $+x$. The \methodname{} residual policy (blue) tracks the reference; the nominal
controller (violet) curves away from it, the PID (orange) proceeds at an incorrect heading, and the
pure RL policy (green) reduces the drift. The PID gains are tuned on the $0.95$ variant and frozen
for the other.}
\label{fig:straight}
\end{figure*}

To assess each controller's ability to reject persistent yaw bias while maintaining the
commanded forward motion, we evaluate straight-line tracking under a zero yaw-rate command in
Case Study~1. \Cref{tab:cmd-straight} lists the language instruction and its decoded velocity
command. \Cref{tab:straight} reports position RMSE, and \cref{fig:straight} shows the
corresponding trajectories. The nominal controller reaches \SI{3.23}{\meter} and
\SI{2.88}{\meter} on the $0.95$ and $1.05$ variants, whereas the residual policy remains at
\SI{0.07}{\meter} on both.

\begin{table}[t]
\centering
\caption{Case Study~1 language instruction and decoded velocity command. Each phase is
(forward speed, yaw rate, hold duration) in \si{\meter\per\second},
\si{\radian\per\second}, and \si{\second}.}
\label{tab:cmd-straight}
\begin{tabular}{@{}p{0.54\columnwidth}p{0.38\columnwidth}@{}}
\toprule
Instruction & Decoded velocity-command \\
\midrule
``Go forward 5 meters.'' &
  $(0.50,\; 0,\; 10.00)$ \\
\bottomrule
\end{tabular}
\end{table}

The nominal trajectories explain the large position RMSE. A zero yaw command assigns equal
wheel targets, but the right-motor offset of \eqref{eq:motor-bias} lowers the right-wheel duty
relative to the left. Together with unequal traction, this creates a persistent ground-speed
differential that turns the robot away from the straight reference and reduces its forward
progress. The motor offset and traction imbalance are shared platform characteristics. At both
wheel-geometry scales, they preserve the direction of the ground-speed differential, so both
variants curve in the same direction. The wheel-geometry scale changes the magnitude of the
differential and hence the curvature and position error. The dominant error is therefore missed
forward progress rather than lateral deviation alone.

The PID controller is intended to correct this systematic veer. Its gains are selected by
grid search on the $0.95$ variant using the same cumulative reward as the residual policy. The
optimal heading-integral gain is zero; every candidate with a larger gain produces a lower
cumulative reward. The resulting controller therefore damps the yaw rate but does not use
accumulated heading error to correct the direction. Once the yaw rate reaches zero, the robot
continues along the wrong heading and reaches \SI{1.27}{\meter} on the tuning variant.

The pure RL policy reduces the nominal drift on both variants, but its error remains four
to nine times that of the residual policy. The PID and pure RL policies exchange rank
between variants, whereas the nominal and residual policies remain the least and most
accurate, respectively.

\begin{table}[t]
\centering
\caption{Case Study~1, straight line ($\cmdwz = 0$). Position RMSE (\si{\meter}) on the
trajectories shown in \cref{fig:straight}.}
\label{tab:straight}
\begin{tabular}{@{}lcccc@{}}
\toprule
Variant & Nominal & PID & Pure RL & \shortstack{\methodname{}\\(proposed)} \\
\midrule
$0.95$ (PID tuned here) & 3.23 & 1.27 & 0.29 & \textbf{0.07} \\
$1.05$                  & 2.88 & 0.35 & 0.61 & \textbf{0.07} \\
\bottomrule
\end{tabular}
\end{table}

\subsection{Case Study 2: Constant-Curvature Arc}
\label{subsec:res-arc}

\begin{figure*}[tb]
\centering
\includegraphics[width=0.60\textwidth]{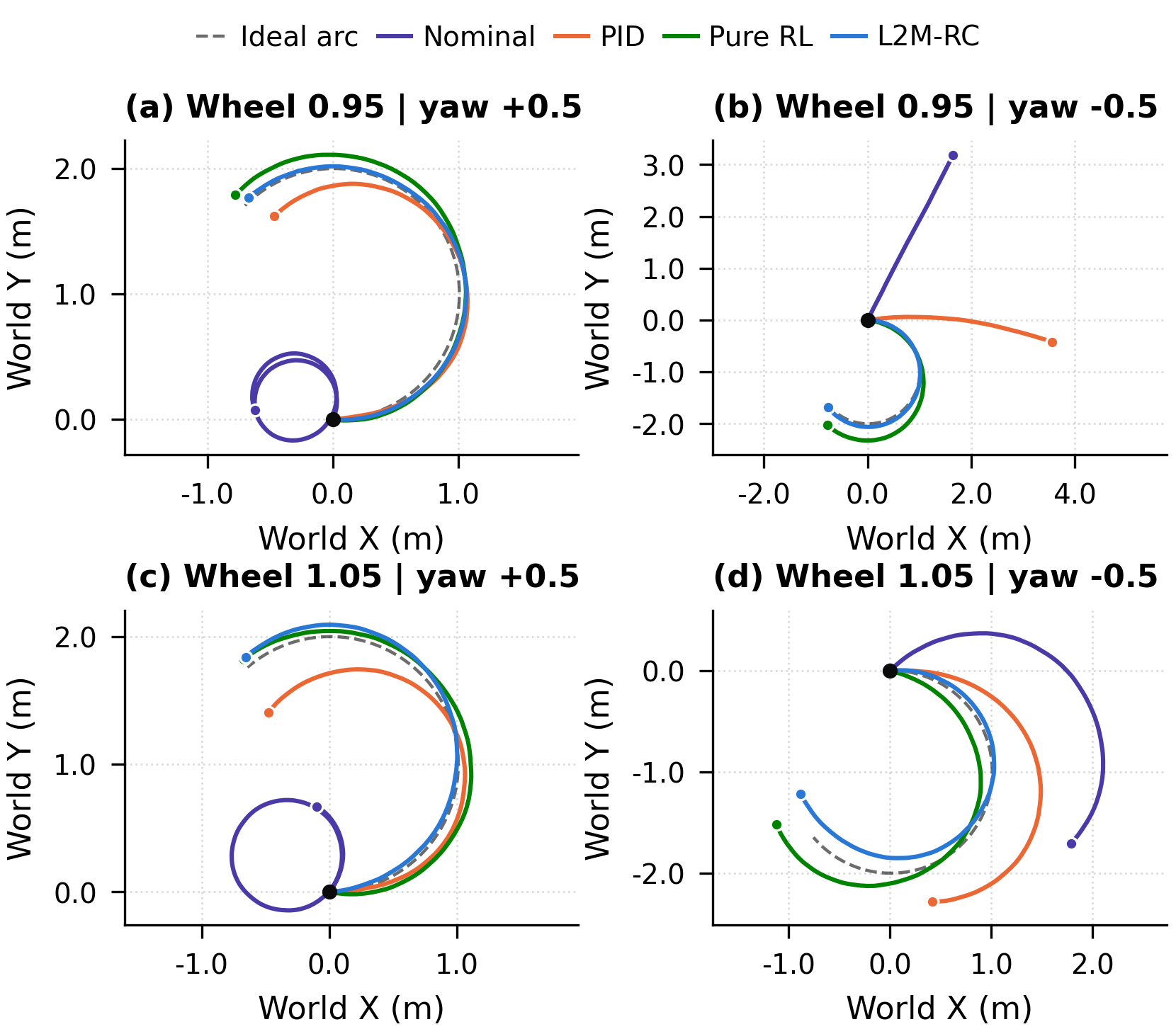}
\caption{Case Study~2 arc-tracking paths (one realization). Panels (a) and (b) show positive and
negative yaw commands, respectively, on the $0.95$ variant; panels (c) and (d) show the same
commands on the $1.05$ variant. The \methodname{} path follows the reference in every cell,
whereas the PID, tuned on panel (a) and frozen for the rest, departs after the turn direction is
reversed.}
\label{fig:arc}
\end{figure*}

To assess the effect of directional actuation asymmetry on tracking performance under
yaw-command reversal, we evaluate constant-curvature arcs at a fixed forward speed in both turn
directions in Case Study~2. \Cref{tab:cmd-arc} lists the language instructions and decoded commands
for the two turns. \Cref{tab:arc} reports position RMSE for the four command cells, and
\cref{fig:arc} shows the corresponding paths.

\begin{table}[t]
\centering
\caption{Case Study~2 language instructions and decoded velocity commands, one per turn
direction. Each phase is (forward speed, yaw rate, hold duration) in
\si{\meter\per\second}, \si{\radian\per\second}, and \si{\second}.}
\label{tab:cmd-arc}
\begin{tabular}{@{}p{0.54\columnwidth}p{0.38\columnwidth}@{}}
\toprule
Instruction & Decoded velocity-command \\
\midrule
``Could you turn left 225 degrees?'' &
  $(0.50,\; {+}0.50,\; 7.85)$ \\[2pt]
``Please make a 225 degree turn to the right.'' &
  $(0.50,\; {-}0.50,\; 7.85)$ \\
\bottomrule
\end{tabular}
\end{table}

The residual policy is the most accurate controller in every cell. Its largest position RMSE
is \SI{0.21}{\meter}, compared with \SI{3.36}{\meter} for the nominal controller and
\SI{0.34}{\meter} for the pure RL policy. This advantage holds across both wheel-geometry
variants and turn directions.

The PID result depends strongly on the direction used for tuning. Its gains are selected on
the $0.95/{+}0.5$ cell and then held fixed. The contrast between \cref{fig:arc}(a) and (b),
repeated between (c) and (d), shows the effect of reversing the yaw command under fixed gains.
At the $0.95$ wheel-geometry scale, position RMSE increases from \SI{0.18}{\meter} to
\SI{2.32}{\meter}; at the $1.05$ scale, it increases from \SI{0.21}{\meter} to
\SI{0.82}{\meter}. Reversing the yaw command therefore has a larger effect than changing
wheel geometry with the turn direction held fixed. This directional dependence is consistent
with the signed motor asymmetry described in \cref{subsec:deficiency}.

The position-error pattern is explained by steady-state yaw-rate bias rather than yaw-rate
fluctuation. The residual policy maintains a bias below \SI{0.01}{\radian\per\second} in
every cell against a command of \SI{0.5}{\radian\per\second}. By contrast, the nominal
controller has a bias of \SI{0.83}{\radian\per\second} on the $0.95/{+}0.5$ cell, and the
frozen PID has a bias of the same order on the reversed turn. The yaw-rate standard deviation
remains comparable across the four controllers.

\subsubsection{PID Gain Transfer}
\label{subsec:res-pid}
We further evaluate how PID gains selected on one turn direction transfer across the arc
conditions. The PID baseline uses the gains selected once on the $0.95/{+}0.5$ cell and freezes
them in the remaining cells. \Cref{tab:transfermatrix} compares that gain set with a separate
fit on the reverse-turn condition. The positive-turn set has a worst-case error of
\SI{2.32}{\meter}, whereas the reverse-turn set remains within \SI{0.59}{\meter}. The residual
policy remains within \SI{0.21}{\meter} in every cell. This comparison does not change the
frozen PID used in \cref{tab:arc}; it shows that performance at one tuning condition does not
identify the gain set that covers the evaluated envelope.

\begin{table}[t]
\centering
\caption{Case Study~2, constant-curvature arc. Position RMSE (\si{\meter}) on the realization
of \cref{fig:arc}. The PID is tuned on the first cell and frozen for the rest.}
\label{tab:arc}
\begin{tabular}{@{}lcccc@{}}
\toprule
Variant / $\cmdwz$ (\si{\radian\per\second}) & Nominal & PID & Pure RL & \shortstack{\methodname{}\\(proposed)} \\
\midrule
$0.95\,/\,{+}0.5$ (tuned) & 1.52 & 0.18 & 0.09 & \textbf{0.05} \\
$0.95\,/\,{-}0.5$         & 3.36 & 2.32 & 0.24 & \textbf{0.06} \\
$1.05\,/\,{+}0.5$         & 1.62 & 0.21 & 0.08 & \textbf{0.07} \\
$1.05\,/\,{-}0.5$         & 1.71 & 0.82 & 0.34 & \textbf{0.21} \\
\bottomrule
\end{tabular}
\end{table}

\begin{table}[t]
\centering
\caption{Case Study~2, diagnostic transfer across tuning points. Each row is a gain set obtained by tuning on
one command direction, then evaluated in all four cells. Position RMSE (\si{\meter}). The
four per-cell searches collapse to two distinct controllers.}
\label{tab:transfermatrix}
\footnotesize
\setlength{\tabcolsep}{4pt}
\begin{tabular}{@{}lcccc@{}}
\toprule
& \multicolumn{2}{c}{$0.95$} & \multicolumn{2}{c}{$1.05$} \\
\cmidrule(lr){2-3}\cmidrule(lr){4-5}
Gain set & ${+}0.5$ & ${-}0.5$ & ${+}0.5$ & ${-}0.5$ \\
\midrule
Tuned on ${+}0.5$        & 0.18 & 2.32 & 0.21 & 0.82 \\
Tuned on ${-}0.5$        & 0.15 & 0.59 & 0.07 & 0.58 \\
\methodname{} (proposed, one policy) & \textbf{0.05} & \textbf{0.06} & \textbf{0.07} & \textbf{0.21} \\
\bottomrule
\end{tabular}
\end{table}

\subsection{Case Study 3: Sequential Commands}
\label{subsec:res-seq}

\begin{figure*}[tb]
\centering
\includegraphics[width=0.60\textwidth]{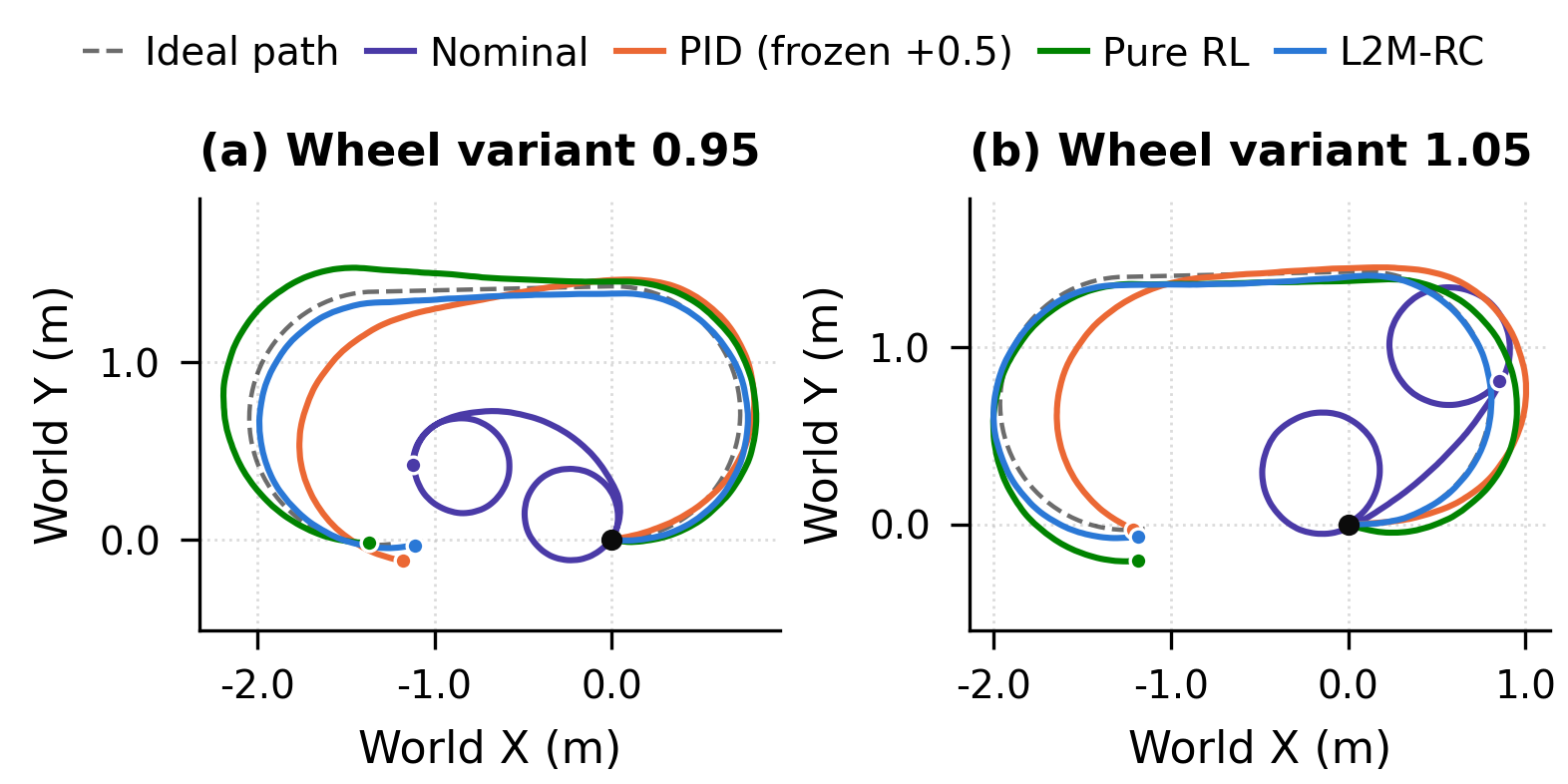}\par\vspace{2pt}
\includegraphics[width=0.60\textwidth]{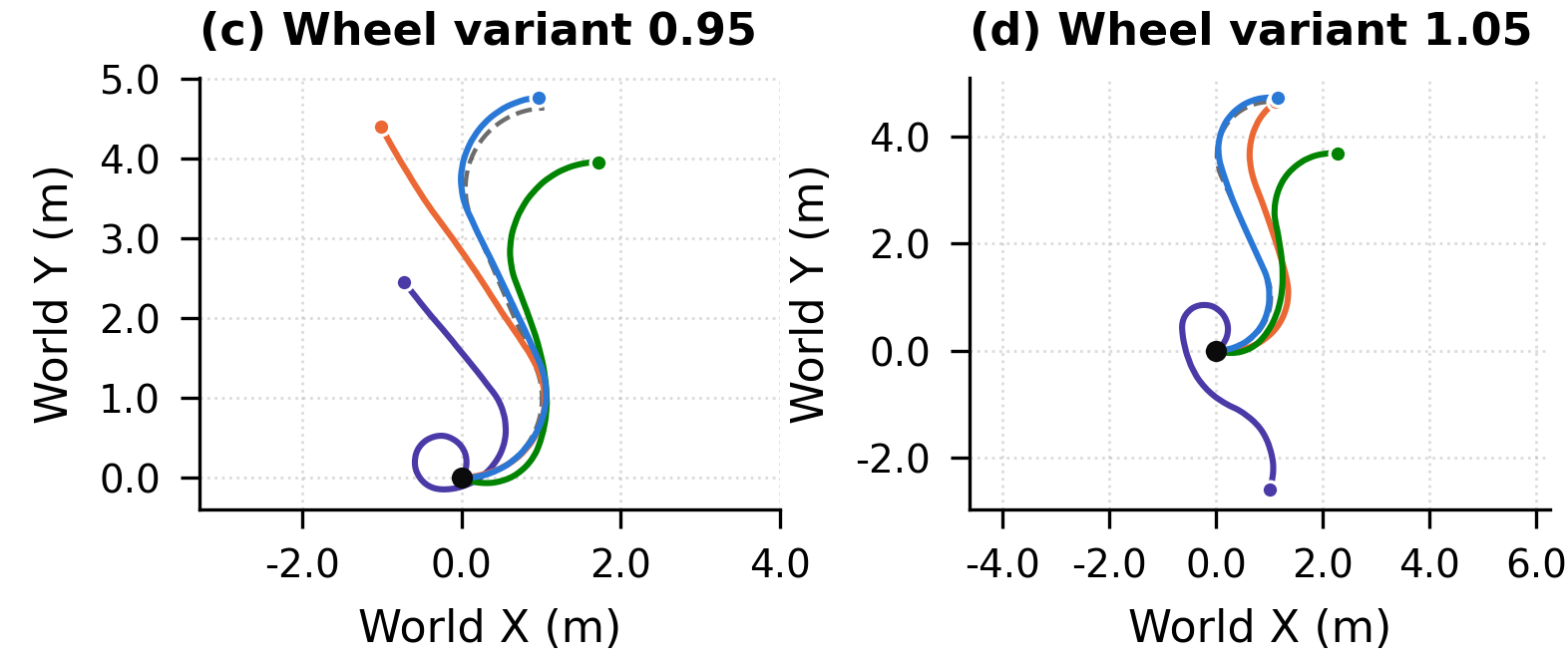}
\caption{Case Study~3 sequential-command paths. Panels (a) and (b) show Command Sequence~1 with
repeated same-direction turns on the $0.95$ and $1.05$ variants, respectively; panels (c) and
(d) show Command Sequence~2 with a direction reversal on the same variants.}
\label{fig:seq}
\end{figure*}

To assess tracking when the velocity command changes within a trial, including a turn-direction
reversal, we evaluate piecewise-constant yaw-rate commands in Case Study~3. Command Sequence~1 returns to the same
turn direction after a straight segment, whereas Command Sequence~2 reverses the turn direction.
\Cref{tab:cmd-seq} lists the language instruction and decoded command sequence for each schedule.
The schedules separate response to command changes from directional transfer. \Cref{tab:seq} and
\cref{fig:seq} report position RMSE and the corresponding paths. The residual policy remains
within \SI{0.13}{\meter} in all four evaluations; on Command Sequence~2, every other controller has at
least four times larger position RMSE.

\begin{table}[t]
\centering
\caption{Case Study~3 language instructions and decoded velocity commands, one per schedule.
Each phase is (forward speed, yaw rate, hold duration) in \si{\meter\per\second},
\si{\radian\per\second}, and \si{\second}.}
\label{tab:cmd-seq}
\begin{tabular}{@{}p{0.50\columnwidth}p{0.42\columnwidth}@{}}
\toprule
Instruction & Decoded velocity-command \\
\midrule
``Curve left 180 degrees with a 0.714 meter radius, drive straight for 1.35 meters, then curve left 190 degrees with the same radius.'' &
  $(0.50,\; {+}0.70,\; 4.49)$, $(0.50,\; 0,\; 2.70)$, $(0.50,\; {+}0.70,\; 4.74)$ \\[2pt]
``Turn left 115 degrees at a 1 meter radius, go forward 2 meters, then turn right 115 degrees.'' &
  $(0.50,\; {+}0.50,\; 4.01)$, $(0.50,\; 0,\; 4.00)$, $(0.50,\; {-}0.50,\; 4.01)$ \\
\bottomrule
\end{tabular}
\end{table}

\begin{table}[t]
\centering
\caption{Case Study~3, sequential commands. Position RMSE (\si{\meter}) on the realizations
shown in \cref{fig:seq}. Command Sequence~1 follows ${+}0.7 \rightarrow 0 \rightarrow
{+}0.7$ and Command Sequence~2 follows ${+}0.5 \rightarrow 0 \rightarrow
{-}0.5$~\si{\radian\per\second}. The reported window begins at the first turn.}
\label{tab:seq}
\begin{tabular}{@{}llcc@{}}
\toprule
Variant & Controller & \shortstack{Command\\Sequence~1} & \shortstack{Command\\Sequence~2} \\
\midrule
\multirow{4}{*}{$0.95$}
 & Nominal     & 1.10          & 2.00 \\
 & PID         & 0.27          & 0.68 \\
 & Pure RL  & 0.13          & 0.93 \\
 & \methodname{} (proposed) & \textbf{0.08} & \textbf{0.07} \\
\midrule
\multirow{4}{*}{$1.05$}
 & Nominal     & 1.78          & 3.88 \\
 & PID         & 0.42          & 0.53 \\
 & Pure RL  & 0.12          & 1.26 \\
 & \methodname{} (proposed) & \textbf{0.05} & \textbf{0.13} \\
\bottomrule
\end{tabular}
\end{table}

\subsubsection{Command Sequence 1: Repeated Same-Direction Turns}
Command Sequence~1, shown in \cref{fig:seq}(a) and (b), follows ${+}0.7 \rightarrow 0 \rightarrow
{+}0.7$ and tests command changes without a reversal. Although training uses constant commands, the residual paths follow the
first arc, intervening straight segment, and second arc on both variants. The nominal controller
continues to accumulate systematic veer across the three segments. The PID and pure RL
controllers reduce that error, but their path deviations accumulate over the complete schedule.
The result shows that the residual policy responds to repeated command changes that do not
appear as sequences during training.

\subsubsection{Command Sequence 2: Reversing Turn Direction}
Command Sequence~2, shown in \cref{fig:seq}(c) and (d), follows ${+}0.5 \rightarrow 0 \rightarrow
{-}0.5$ and adds a reversal to the changing-command setting. The PID directional-transfer limitation identified in
\cref{subsec:res-arc} appears again after the reversal. The reversal also separates the two
learned controllers, unlike the same-direction transitions in Command Sequence~1. Relative to
Command Sequence~1, the residual policy's position RMSE changes by no more than a factor of three,
whereas the pure RL policy's position RMSE increases by roughly seven- to tenfold. Together with the directional-transfer result of \cref{subsec:res-arc}, the larger degradation
under Command Sequence~2 indicates that turn-direction reversal is a key contributor to the
performance gap between the learned controllers.
\section{Conclusion}
\label{sec:conclusion}

This paper presents \methodname{}, a calibration-free language-to-motion control framework
under hardware variation. The fine-tuned language parser maps free-form instructions to structured actions, and a
deterministic decoder converts those actions to velocity commands. The parser produces executable command
sequences for all $22$ complete unseen instructions and refuses most instructions that omit a
required magnitude. The residual controller retains the nominal differential-drive mapping and
learns a wheel-level correction from onboard motion signals, using neither a global-position
estimate nor a per-robot parameter measurement. The evaluation compares \methodname{} with
three baseline controllers: the nominal controller, a tuned PID controller, and a pure RL
controller. Across straight-line, arc, and sequential-command studies on unseen wheel-geometry
variants, \methodname{} achieves lower position RMSE in every comparison. The nominal controller
accumulates systematic trajectory error under the modeled actuation and contact effects, the PID
result depends on the operating condition used for gain tuning, and the pure RL policy is less
accurate under the common training budget. Future work can extend the framework to physical robot
fleets, broader distributions of per-robot geometry, actuation, and contact effects, including
flex-induced wheel wobble, and continuously varying velocity commands.

\bibliographystyle{IEEEtran}
\bibliography{references}

\end{document}